\documentclass{article}
\usepackage{graphicx}
\usepackage{amsmath,amssymb,amsthm,bbm}
\usepackage{booktabs}
\usepackage[margin=1in]{geometry}
\usepackage{parskip}
\usepackage{xcolor}
\definecolor{darkblue}{rgb}{0,0.2,0.7}
\usepackage[colorlinks=true,linkcolor=darkblue,citecolor=darkblue,urlcolor=darkblue]{hyperref}
\hypersetup{pdftitle={A Gated MLP Is a Mixture of Rank-1 Experts}, pdfauthor={Brandon Hsu}}

\newtheorem{proposition}{Proposition}
\theoremstyle{definition}
\newtheorem{definition}{Definition}
\theoremstyle{remark}
\newtheorem{remark}{Remark}

\newcommand{\R}{\mathbb{R}}
\newcommand{\Wg}{W_{\mathrm{g}}}
\newcommand{\Wu}{W_{\mathrm{u}}}
\newcommand{\Wd}{W_{\mathrm{d}}}
\newcommand{\Wr}{W_{\mathrm{r}}}
\newcommand{\bWg}{\bar W_{\mathrm{g}}}
\newcommand{\bWu}{\bar W_{\mathrm{u}}}
\newcommand{\bWd}{\bar W_{\mathrm{d}}}
\DeclareMathOperator{\diag}{diag}

\DeclareMathOperator{\SiLU}{SiLU}
\newcommand{\MLP}{\operatorname{MLP}}
\DeclareMathOperator{\MoE}{MoE}

\title{A Gated MLP Is a Mixture of Rank-1 Experts\vspace{-0.5ex}}
\author{Brandon Hsu \\ UC San Diego}
\date{\vspace{-2ex}}

\begin{document}

\maketitle

\begin{abstract}
We show that gated MLPs and mixture-of-experts (MoE) layers, two standard components of modern AI models, are more closely related than commonly recognized. In fact, a gated MLP is a special case of an MoE layer. To be precise, a gated MLP of hidden width $m$ is functionally equivalent to an MoE with $m$ rank-$1$ experts whose router uses the same gating function as the gated MLP. This equivalence holds for any activation function and with top-$k$ routing. Conversely, an MoE whose experts are gated MLPs can be computed with a single wide gated MLP and a router. In practice, the difference between gated MLPs and MoE layers is therefore a matter of design: how expressive to make each expert and how sparse to make the gating function.
\end{abstract}

\section{Introduction}

Gated MLPs~\cite{dauphin2017,shazeer2020} and mixture-of-experts (MoE) layers~\cite{jacobs1991,shazeer2017} were developed separately and for different purposes: gated MLPs to improve upon the standard MLP, and MoE layers to scale model size without a proportional increase in inference cost. In this short note, we show that gated MLPs and MoE layers share the same functional form: a gated MLP is a special case of an MoE. Specifically, a gated MLP of hidden width $m$ is functionally equivalent to an MoE with $m$ experts when each expert is a rank-$1$ linear map and when the router uses the same gating function as the gated MLP (Proposition~\ref{prop:main}). A gated MLP can therefore be seen as an MoE whose experts are rank-$1$ matrices rather than subnetworks. Conversely, a standard MoE, whose experts are gated MLPs~\cite{mixtral,deepseekv3}, can be computed with a single wide gated MLP, where the experts are stacked into one layer and the router combines their outputs via a weighted sum (Proposition~\ref{prop:block}). In addition, for many common activation functions, including ReLU, SiLU, and GELU, a standard MLP is a special case of a gated MLP (Remark~\ref{rem:mlp}), and sparse autoencoders~\cite{cunningham2024,bricken2023} and transcoders~\cite{dunefsky2024} are examples of such MLPs (Remark~\ref{rem:sae}).~Nevertheless, gated MLPs and standard MoE layers differ in practice due to design decisions, such as how expressive to make each expert and how sparse to make the gating function (Section~\ref{sec:remarks}).

\section{Notation}

Let $x \in \R^d$ be the input. Let $\phi:\R\to\R$ be an activation function applied elementwise, for example ReLU, the sigmoid function $\sigma$, SiLU, or GELU. Let $\mathbf{1}_n \in \R^n$ be the all-ones vector, $I_n \in \R^{n\times n}$ be the identity matrix, and $\otimes$ be the Kronecker product. For vectors $a, b$ of equal length, $a \odot b$ is the elementwise product and $\diag(a)$ is the diagonal matrix with $a$ on its diagonal. It follows that
\begin{equation}
\diag(a)\, b \;=\; a \odot b \;=\; b \odot a \;=\; \diag(b)\, a. \label{eq:diag}
\end{equation}

\section{Definitions}

We consider two-layer networks without loss of generality. We also omit bias vectors, which most current AI models do not use.

\begin{definition}[Gated MLP]\label{def:mlp}
Let $\Wg, \Wu \in \R^{m\times d}$ and $\Wd \in \R^{d\times m}$. The gated MLP is
\begin{equation}
\MLP(x) \;=\; \Wd\big(\phi(\Wg x) \odot \Wu x\big). \label{eq:mlp}
\end{equation}
We call $\Wg$ the gate projection and $\phi(\Wg x)$ the gate. With $\phi = \sigma$, \eqref{eq:mlp} is the GLU~\cite{dauphin2017}, with $\phi = \SiLU$ it is SwiGLU~\cite{shazeer2020}, and with $\phi = \mathrm{GELU}$ it is GeGLU~\cite{shazeer2020}. For comparison, the standard MLP is $\Wd\,\phi(\Wu x)$.
\end{definition}

\begin{definition}[Mixture of experts]\label{def:moe}
Let $f_1,\dots,f_E:\R^d\to\R^d$ be the experts and $\Wr\in\R^{E\times d}$ be the router, with router weights $g(x) = \phi(\Wr x) \in \R^E$. The MoE is
\begin{equation}
\MoE(x) \;=\; \sum_{i=1}^{E} g_i(x)\, f_i(x) \;=\; F(x)\, g(x), \label{eq:moe-matrix}
\end{equation}
where $F(x) = \big[f_1(x)\;\cdots\;f_E(x)\big] \in \R^{d\times E}$ is the matrix of expert outputs.
\end{definition}

\section{The equivalence}

Let $w_i \in \R^d$ be the $i$-th column of $\Wd$ and let $u_i^\top \in \R^d$ be the $i$-th row of $\Wu$.

\begin{proposition}[Gated MLP $=$ MoE of rank-$1$ experts]\label{prop:main}
Let $E = m$ and $\Wr = \Wg$, and define the experts~as
\begin{equation}
F(x) \;=\; \Wd \diag(\Wu x), \qquad \text{so that}\quad f_i(x) = w_i\,(u_i^\top x).
\end{equation}
Then $\MoE(x) = \MLP(x)$ for all $x$.
\end{proposition}

\begin{proof}
\begin{alignat*}{2}
\MoE(x) &= F(x)\, g(x) &\quad& \text{(by definition of $\MoE$)} \\
&= \Wd \diag(\Wu x)\, \phi(\Wg x) && \text{(where $F(x) = \Wd\diag(\Wu x)$, $g(x) = \phi(\Wg x)$)} \\
&= \Wd\big(\phi(\Wg x)\odot \Wu x\big) && \text{(since $\diag(a)\,b = b\odot a$)} \\
&= \MLP(x) && \text{(by definition of $\MLP$)}. \qedhere
\end{alignat*}
\end{proof}

That is, the gated MLP is functionally equivalent to a mixture of $m$ experts in which expert $i$ is the rank-$1$ linear map $x \mapsto w_i\,(u_i^\top x)$ and the router computes $g(x) = \phi(\Wg x)$, which is the same gate used by the gated MLP. In other words, each expert here is a rank-$1$ matrix corresponding to a single neuron of the gated MLP. Table~\ref{tab:corr} summarizes how each component of the gated MLP corresponds to the MoE.

\paragraph{Note.} A similar observation is described informally in Section~3 of Lee et al.~\cite{lee2024cats}.

\begin{table}[h]
\centering
\caption{Correspondence between the gated MLP and the mixture of experts in Proposition~\ref{prop:main}.}
\label{tab:corr}
\vspace{4pt}
\begin{tabular}{ll}
\toprule
Gated MLP & Mixture of experts \\
\midrule
hidden width $m$ & number of experts $E$ \\
gate projection $\Wg$ & router $\Wr$ \\
gate $i$: $\phi(\Wg x)_i$ & router weight $g_i(x)$ \\
neuron $i$: $w_i\,(u_i^\top x)$ & expert output $f_i(x)$ \\
\bottomrule
\end{tabular}
\end{table}

\section{MoE with gated MLP experts}

In standard MoE layers~\cite{mixtral,deepseekv3}, each expert is itself a gated MLP of width $m$ with its own weights:
\begin{equation}
f_i(x) \;=\; \Wd^{(i)}\big(\phi(\Wg^{(i)} x) \odot \Wu^{(i)} x\big), \qquad \Wg^{(i)},\Wu^{(i)}\in\R^{m\times d},\; \Wd^{(i)}\in\R^{d\times m}.
\end{equation}
Instead of being kept separate, the weights of all $E$ experts can be stacked into matrices of width $Em$:
\begin{equation}
\bWg = \begin{bmatrix}\Wg^{(1)}\\ \vdots\\ \Wg^{(E)}\end{bmatrix},\quad
\bWu = \begin{bmatrix}\Wu^{(1)}\\ \vdots\\ \Wu^{(E)}\end{bmatrix},\quad
\bWd = \big[\Wd^{(1)}\;\cdots\;\Wd^{(E)}\big].
\end{equation}
The hidden activations of all experts are then the stacked vector
\begin{equation}
z(x) \;=\; \phi(\bWg x)\odot \bWu x \;=\; \begin{bmatrix} z^{(1)}(x)\\ \vdots\\ z^{(E)}(x)\end{bmatrix} \in \R^{Em}, \qquad z^{(i)}(x) = \phi(\Wg^{(i)} x)\odot \Wu^{(i)} x \in \R^{m},
\end{equation}
where $z^{(i)}(x)$ holds the hidden activations of expert $i$. We call $z^{(i)}(x)$ the $i$-th block of $z(x)$. As in Definition~\ref{def:moe}, the router weights are $g(x) = \phi(\Wr x) \in \R^E$, where $g_i(x)$ is the weight for expert $i$. To weight each block by its router weight, let $P = I_E \otimes \mathbf{1}_m \in \R^{Em\times E}$, so that $P\,g(x) \in \R^{Em}$ applies the router weight $g_i(x) \in \R$ equally to all $m$ neurons of expert $i$. Since each expert's output is $f_i(x) = \Wd^{(i)} z^{(i)}(x)$, the matrix of expert outputs can be written as the following stacked matrix:
\begin{equation}
F(x) \;=\; \big[\Wd^{(1)} z^{(1)}(x)\;\cdots\;\Wd^{(E)} z^{(E)}(x)\big] \;=\; \bWd \diag(z(x))\, P,
\end{equation}
where $\diag(z(x))\,P$ is the block-diagonal matrix with blocks $z^{(1)}(x),\dots,z^{(E)}(x)$.

\begin{proposition}[MoE as a stacked gated MLP]\label{prop:block}
Let the experts be the gated MLPs above. Then
\begin{equation*}
\MoE(x) \;=\; \bWd\big(P\,g(x) \odot \phi(\bWg x) \odot \bWu x\big) \quad \text{for all } x.
\end{equation*}
\end{proposition}

\begin{proof}
\begin{alignat*}{2}
\MoE(x) &= F(x)\, g(x) &\quad& \text{(by definition of $\MoE$)} \\
&= \bWd \diag(z(x))\, P\, g(x) && \text{(where $F(x) = \bWd\diag(z(x))\,P$)} \\
&= \bWd\big(P\,g(x)\odot z(x)\big) && \text{(since $\diag(a)\,b = b\odot a$)} \\
&= \bWd\big(P\,g(x)\odot \phi(\bWg x)\odot \bWu x\big) && \text{(by definition of $z(x)$)}. \qedhere
\end{alignat*}
\end{proof}

That is, an MoE whose experts are gated MLPs can be computed with a single gated MLP of width $Em$, where the experts are stacked into one layer and the $m$ neurons of expert $i$ are weighted by the router weight $g_i(x)$. In Proposition~\ref{prop:main} each expert is a rank-$1$ matrix, whereas here each expert is a gated MLP.

\section{Remarks}\label{sec:remarks}

\begin{remark}[Routing functions]\label{rem:routing}
Since the propositions hold for any activation function $\phi$, they also apply to sigmoid~\cite{dauphin2017}, SiLU~\cite{shazeer2020}, and ReLU~\cite{shazeer2020} gates. Moreover, the proof of Proposition~\ref{prop:main} never requires $\phi$ to be applied elementwise, so it holds for vector-valued gating functions such as softmax~\cite{shazeer2017}. Likewise, the router in Proposition~\ref{prop:block} may use any such function. In practice, MoE routers additionally apply top-$k$ selection~\cite{shazeer2017,mixtral,deepseekv3}, which keeps only the $k$ largest router weights. Applying the same top-$k$ selection to the gate of a gated MLP produces the same effect. Therefore, the equivalence still holds.
\end{remark}

\begin{remark}[Sparsity]
Definition~\ref{def:moe} does not place a sparsity constraint on the router weights $g(x)$. In practice, MoE layers constrain $g(x)$ to be sparse, which enables a reduction in inference cost. The equivalence in Proposition~\ref{prop:main} holds with or without sparsity (Remark~\ref{rem:routing}).~Nevertheless, gated MLPs and standard MoE~layers do differ when applied in practice. A gated MLP consists of $m$ rank-$1$ experts, is trained without explicit sparsity constraints, and computes all $m$ experts at inference. An MoE, in contrast, consists of $E$ subnetwork experts, is trained with explicit sparsity constraints, and computes only the top-$k$ of its $E$ experts at inference.
\end{remark}

\begin{remark}[MLPs and gated MLPs]\label{rem:mlp}
By Definition~\ref{def:mlp}, a standard MLP is functionally equivalent to a gated MLP when $\Wg = \Wu$ and when the activation function of the standard MLP can be written as $\phi(z) = z\,\Phi(z)$, where $\Phi$ serves as the gating function. Common activation functions of this form include, for example, ReLU, with $\Phi(z) = \mathbbm{1}[z > 0]$, SiLU, with $\Phi(z) = \sigma(z)$, and GELU, with $\Phi(z) = \Pr(Z \le z)$ for $Z \sim \mathcal{N}(0,1)$. That is, a standard MLP with such an activation function already applies a gating function, and can therefore be seen as a gated MLP with shared weights $\Wg = \Wu$. Nevertheless, the key difference between standard MLPs and gated MLPs is that gated MLPs use separate weights $\Wg$ and $\Wu$, i.e., $\Wg \neq \Wu$.
\end{remark}

\begin{remark}[Sparse autoencoders and transcoders]\label{rem:sae}
In AI interpretability, sparse autoencoders (SAEs)~\cite{cunningham2024,bricken2023} and transcoders~\cite{dunefsky2024} aim to decompose model activations into sparse, interpretable features. Both take the form of a standard MLP with a very large hidden width $m$, and both are trained to produce sparse hidden activations. The objective of an SAE is to reconstruct its input, whereas the objective of a transcoder is to approximate the output of a trained MLP. Since SAEs and transcoders use activation functions such as ReLU, they can be seen as gated MLPs with shared weights $\Wg = \Wu$ (Remark~\ref{rem:mlp}). Gated variants of SAEs and transcoders can be obtained by replacing the standard MLP with a gated MLP, so that $\Wg \neq \Wu$. By Proposition~\ref{prop:main} and Remark~\ref{rem:routing}, these gated variants are MoEs with $m$ rank-$1$ experts and sparse router~weights.
\end{remark}

\begin{remark}[Attention]\label{rem:attn}
In sequence modeling, attention~\cite{bahdanau2015,vaswani2017} is a key mechanism for combining information across a sequence of inputs by weighting each input according to its relevance to a specific input. By an extension of Definition~\ref{def:moe}, this weighted combination can also be written as an MoE whose mixture is defined over a sequence of inputs. Under this extension, the experts are the linear projections of the inputs, and the router weights are the attention weights for a specific input. That is, attending to different inputs corresponds to routing to different experts. Nevertheless, the connection between MoE and attention is not widely recognized. Perhaps this is because an MoE layer typically processes each input in a sequence independently of other inputs, whereas an attention layer processes each input jointly with other inputs.
\end{remark}

\end{document}